# Bias and Fairness Analysis of FAERS Conforming to Mehrabi et al. Framework: Evidence from Notable Pharmacovigilance Case Studies

**Yu-Sian Ge and Wen-Yang Lin***

Dept. of Computer Science and Information Engineering
National University of Kaohsiung, Taiwan
*Corresponding author, email: wylin@nuk.edu.tw

** Details of this study are available in the GitHub repository https://github.com/wylin-nuk/Bias_Fairness_FAERS_Notable_Cases

## Abstract

The U.S. Food and Drug Administration Adverse Event Reporting System (FAERS) is one of the most widely used spontaneous reporting systems for post-marketing pharmacovigilance and adverse drug reaction (ADR) surveillance. Although FAERS has contributed substantially to drug safety monitoring, concerns persist regarding demographic imbalance, reporting behavior, and methodological limitations that may introduce bias into pharmacovigilance analyses. Existing studies have primarily examined individual forms of reporting bias, while comprehensive, fairness-oriented investigations across the entire pharmacovigilance data lifecycle remain limited. This study systematically analyzes bias and fairness issues in FAERS using the bias framework proposed by Mehrabi et al. and evaluates their impact on ADR signal detection. Five representative pharmacovigilance case studies, AVANDIA, TYSABRI, ZELNORM, WARFARIN, and REVATIO, were examined using FAERS data from 2004Q1 to 2019Q1. We analyzed demographic distributions, outcome severity patterns, subgroup-specific signal detection results, and seven widely used disproportionality measures, including ROR, PRR, MHRA, BCPNN, MGPS, SPRT, and Yule’s Q. The results reveal that eleven of nineteen bias categories described in the Mehrabi framework are present in FAERS. Among the three stages of the data lifecycle, the Data-to-Algorithm stage exhibits the highest concentration of bias, containing six of seven (85%) identified bias types. Empirical analyses demonstrate that representation bias, aggregation bias, measurement bias, omitted variable bias, and evaluation bias can substantially alter detected safety signals, particularly among demographic minority populations. These findings demonstrate that fairness considerations are critical for reliable pharmacovigilance and suggest that future ADR signal-detection systems should incorporate bias-aware data processing, subgroup evaluation, and fairness-oriented validation strategies.

# 1. Introduction

Post-marketing pharmacovigilance plays a crucial role in monitoring medication safety after regulatory approval [1][2]. Clinical trials are generally conducted in controlled environments with relatively limited sample sizes and strict inclusion criteria. Consequently, many rare, delayed, or population-specific adverse drug reactions may not be identified until drugs are widely used in real-world settings. To address this limitation, regulatory agencies have established spontaneous reporting systems to facilitate large-scale surveillance of post-marketing drug safety.

Among these systems, the FDA Adverse Event Reporting System (FAERS) [3] is one of the largest and most influential pharmacovigilance databases worldwide. It collects reports from healthcare professionals, consumers, pharmaceutical manufacturers, and other stakeholders regarding suspected adverse drug events. The database serves as a primary resource for signal detection and regulatory decision-making.

Despite its value, FAERS is inherently susceptible to various biases. Previous studies have identified phenomena such as under-reporting [4], notoriety bias [5], stimulated reporting, and demographic imbalance [6]. However, most previous investigations have focused on isolated forms of bias rather than examining how bias propagates throughout the complete pharmacovigilance lifecycle. As machine learning and data-driven pharmacovigilance become increasingly important [7], a broader understanding of fairness and bias is required to ensure equitable detection of adverse drug reactions across diverse populations.

In artificial intelligence and machine learning research, fairness concerns have been extensively studied through comprehensive frameworks that classify bias across stages of data generation, model development, and decision deployment. The framework proposed by Mehrabi et al. [8] systematically categorizes bias, allowing researchers to identify bias sources throughout the analytical pipeline.

This work applies the Mehrabi bias framework to pharmacovigilance and investigates how different forms of bias manifest within FAERS. Specifically, we examine five representative drugs that either experienced market withdrawal or regulatory intervention due to safety concerns: AVANDIA [9], TYSABRI [10], ZELNORM [11], WARFARIN [12], and REVATIO [13]. These drugs encompass diverse patient populations, disease indications, regulatory histories, and safety profiles, making them suitable case studies for fairness evaluation.

The primary contributions of this study are:

1. To provide a systematic fairness-oriented analysis of FAERS using the Mehrabi framework.
2. To identify and categorize bias sources throughout the pharmacovigilance data lifecycle.
3. To empirically demonstrate how demographic imbalance affects ADR signal detection.
4. To establish practical recommendations for developing fairness-aware pharmacovigilance systems.

# 2. Related Work

## 2.1 Gender Bias in Pharmacovigilance Databases

Rushovich et al. [6] demonstrated substantial sex-related disparities in spontaneous reporting systems by integrating FAERS reports with drug utilization data from the Medical Expenditure Panel Survey. Their study showed that female ADE reports were 45.1% higher than male reports, but the disparity was reduced to 15.0% after adjusting for baseline medication use. These findings suggest that many observed sex differences arise from utilization patterns rather than biological susceptibility alone. However, their analysis focused primarily on population-level correction and did not investigate fairness implications in signal-detection algorithms or subgroup-specific ADR discovery.

## 2.2 Reporting and Operational Biases in FAERS

Maciejewski et al. [5] investigated the impact of notoriety bias and reporting gales in FAERS, showing that intensive media exposure and legal solicitation activities can trigger abnormal surges in adverse-event reporting. These reporting bursts distort disproportionality estimates and may obscure genuine safety signals from competing drugs. Although the proposed filtering and calibration mechanisms improved signal detection, the study did not address demographic fairness or subgroup equity considerations.

## 2.3 Underreporting and Behavioral Biases

Underreporting remains one of the most fundamental limitations of spontaneous reporting systems. A systematic review by García-Abeijon et al. [4] identified lack of reporting knowledge, uncertainty regarding causality, indifference, and overconfidence as major contributors to underreporting among healthcare professionals. Their findings highlight that missing reports often reflect behavioral and organizational factors rather than the absence of drug risk. Consequently, ADR datasets may contain systematic blind spots that affect fairness evaluation and minority-group surveillance.

## 2.4 Fairness in Machine Learning

Recent fairness research has emphasized that bias can emerge throughout the machine-learning lifecycle, not solely from data imbalance. The frameworks proposed by Mehrabi et al. [8] and Suresh and Guttag [14] categorize bias sources across data collection, feature engineering, model development, and deployment stages. While these frameworks have been widely adopted in AI governance research, their application to pharmacovigilance databases remains limited. This study bridges that gap by systematically mapping FAERS bias patterns to the Mehrabi taxonomy.

# 3. Materials and Methods

## 3.1 Study Framework

To systematically dissect bias characteristics in FAERS data and evaluate fairness, we adopted the bias classification proposed by Mehrabi *et al.* (see Figure 1), which classifies bias into three major stages: User-to-Data, Data-to-Algorithm, and Algorithm-to-User. Each category is influenced by the preceding stage, creating a feedback loop that can exacerbate bias. This framework enables systematic analysis of biases arising during data generation, data preparation, algorithm design, and model deployment.

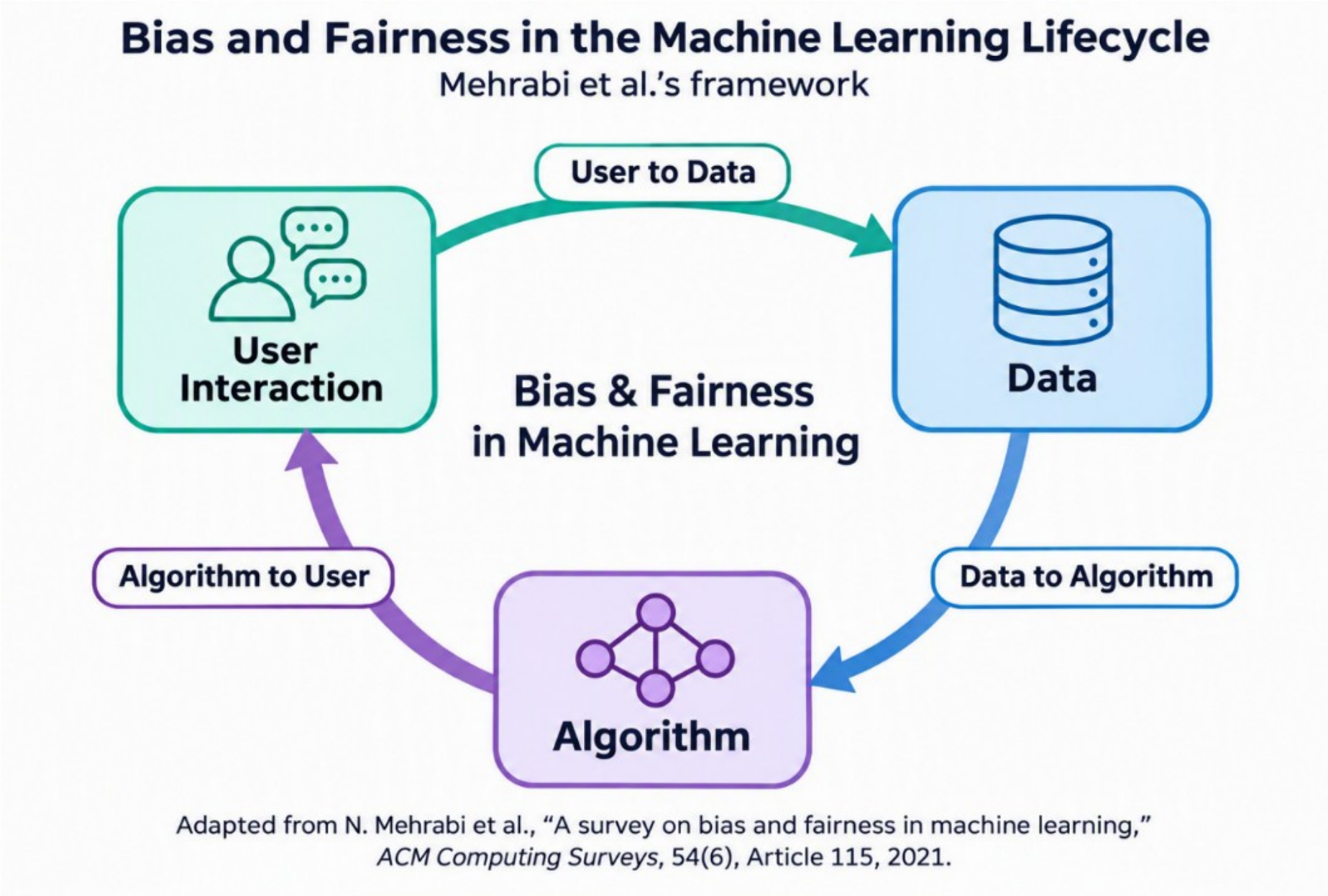

**Figure 1.** The feedback loop proposed by Mehrabi et al. among users, data, and algorithms

## 3.2 Data Source and Case Studies

This study analyzed FAERS reports collected from 2004Q1 through 2019Q1. Specifically, the analysis utilized ADR cubes generated by the iADRs platform [15][16], an online adverse drug reaction analysis system that provides preprocessed FAERS data, including duplicate case removal, standardization of ADR terminology conforming to MedDRA [17], drug normalization, demographic cleaning, and construction of ADR contingency tables. To validate predicted potential ADR signals generated by different statistical signal detection methods, we eliminated null values and curated a ground-truth signal knowledge base extracted from SIDER [18][19] and BioSnap [20].

The selected dataset focused on five representative drugs with notable regulatory histories and pharmacovigilance significance: AVANDIA, TYSABRI, ZELNORM, WARFARIN, and REVATIO.

AVANDIA, approved in 1999 for Type 2 Diabetes in adults (excluding minors, pregnant women, and patients with or at risk for heart failure), faced strict usage restrictions in 2010 due to cardiovascular concerns, and these restrictions were fully lifted in 2013 after a re-evaluation ruled out these risks. Approved in 2004 for Multiple Sclerosis in adults aged 18 to 65, TYSABRI was voluntarily withdrawn in 2005 over PML brain infection risks, then re-approved in 2006 under a strict Risk Evaluation and Mitigation Strategy (REMS) and remains on the market today. ZELNORM, approved in 2002 for Irritable Bowel Syndrome with Constipation (IBS-C) in adult females—and unsuitable for males, seniors over 65, and cardiovascular patients—was withdrawn in 2007 over cardiovascular risks, conditionally re-approved in 2019 for low-risk women under 65, and permanently withdrawn in 2022 due to commercial considerations. In contrast, WARFARIN, approved in 1954 for venous thrombosis, pulmonary embolism, and atrial fibrillation-related thromboembolism across all ages (except pregnant women), has never been withdrawn and remains a foundational anticoagulant. Finally, approved in 2005 for Pulmonary Arterial Hypertension (PAH) in patients aged 1 and older (excluding infants under 1), REVATIO underwent a 2012 safety label modification for pediatric risks and remains a mainstream clinical medication. These case studies therefore provide useful examples for examining demographic bias and fairness in ADR signal detection. Table 1 summarizes the characteristics of the five drugs.

**Table 1.** Characteristics of five selected drugs with notable pharmacovigilance history.

| Drug | Indication | Demographic Restriction | Regulatory Event |
| --- | --- | --- | --- |
| **AVANDIA** | Type II diabetes | Adults | Restriction in 2010 |
| **TYSABRI** | Multiple sclerosis | Adults | Temporary withdrawal |
| **ZELNORM** | IBS-C | Adult female | Market withdrawal |
| **WARFARIN** | Anticoagulant | Broad population | Long-term use |
| **REVATIO** | PAH | Pediatric + adults | Label modification |

## 3.3 Bias Identification Procedure

Previous fairness analysis focused primarily on two sensitive demographic attributes: Sex and Age. We selected these attributes because multiple study drugs exhibit strong demographic restrictions or preferences. For example, ZELNORM is primarily indicated for adult female patients. Such characteristics provide an opportunity to investigate representational fairness and signal-detection disparities across demographic subgroups. In addition, we observed an imbalance in outcome severity in FAERS, with most reported events having severe outcomes like hospitalization, life-threatening events, and death.

To evaluate ADR signal strength, seven established pharmacovigilance metrics were analyzed, including Reporting Odds Ratio (ROR) [21], Proportional Reporting Ratio (PRR) [22], MHRA criterion [23], Bayesian Confidence Propagation Neural Network (BCPNN) [25][26], Multi-item Gamma Poisson Shrinker (MGPS) [27], Sequential Probability Ratio Test (SPRT) [28], and Yule's Q [23]. These methods represent both frequentist and Bayesian approaches commonly used in pharmacovigilance signal detection. Biases were identified through:

1. Demographic distribution analysis.
2. Severity outcome analysis.
3. Stratified subgroup comparisons.
4. Signal-detection comparison under aggregated and disaggregated conditions.
5. Comparison between FAERS distributions and external population distributions.

Each observed phenomenon was mapped to the corresponding category within the Mehrabi framework and will be detailed in the experimental section.

# 4. Experimental Results and Discussion

## 4.1 Demographic Characteristics of FAERS

Across all analyzed drugs, females accounted for 207,885 reports (64.1%), whereas males accounted for 116,313 reports (35.9%). This substantial imbalance suggests that sex-related reporting behavior may influence FAERS data distributions. Regarding age distribution, adults represented 72.1% of reports, while elderly individuals accounted for 26.8%. Pediatric populations collectively contributed less than 1% of reports. This disproportionality indicates limited representation of younger populations in spontaneous reporting systems. Additionally, severe outcomes accounted for 60.38% of reports, compared with 39.62% for non-severe outcomes, suggesting a strong tendency to report severe events preferentially. Table 2 summarizes these statistics.

**Table 2.** A summary of demographics of FAERS data.

| | **Sex** | | **Age** | | | **Outcome** | |
| --- | --- | --- | --- | --- | --- | --- | --- |
| | Male | Female | < 18 | 18-65 | > 65 | Severe | Non-severe |
| **count** | 116,313 | 207,885 | 2,479 | 173,046 | 64,380 | 226,993 | 148,962 |
| **Percent** | 35.9% | 64.1% | 1.1% | 72.1% | 26.8% | 60.38% | 39.62% |

# 4.2 User-to-Data Biases

## Historical Bias

Historical bias arises from societal and clinical realities in place before data collection. Using ZELNORM as an example, clinical guidelines, disease prevalence, and physician prescribing habits all favor treatment among adult female patients. Consequently, demographic imbalances observed within FAERS (see Tables 3 and 4) partially reflect pre-existing clinical practice patterns rather than pure reporting artifacts.

## Population Bias

Population bias occurs when a subgroup does not accurately represent the target population. For example, as shown in Table 3, ZELNORM exhibited a highly skewed user population due to its indication restrictions, creating substantial demographic imbalance and reducing representativeness for male populations. A similar, more skewed pattern is observed in the age distribution, as shown in Table 4.

**Table 3.** Gender distributions of five drugs from 2004Q1 to 2019Q1 in FAERS.

| Gender | AVANDIA | TYSABRI | ZELNORM | WARFARIN | REVATIO | Total |
| --- | --- | --- | --- | --- | --- | --- |
| **Female** | 34,171 | 116,079 | 3,217 | 31,558 | 22,860 | 207,885 |
| **Male** | 43,094 | 35,417 | 427 | 28,792 | 8,583 | 116,313 |
| **Total** | 77,265 | 151,496 | 3,644 | 60,350 | 31,443 | 324,198 |

**Table 4.** Age distribution of five drugs from 2004Q1 to 2019Q1 in FAERS

| Age | AVANDIA | TYSABRI | ZELNORM | WARFARIN | REVATIO | Total |
| --- | --- | --- | --- | --- | --- | --- |
| **Neonates** | 3 | 225 | 2 | 12 | 23 | 265 |
| **Infants** | 8 | 35 | 3 | 51 | 263 | 360 |
| **Children** | 12 | 33 | 17 | 261 | 580 | 903 |
| **Adolescents** | 7 | 344 | 27 | 320 | 253 | 951 |
| **Adult** | 40,594 | 97,227 | 1,939 | 20,143 | 13,143 | 173,046 |
| **Elderly** | 19,261 | 4,220 | 630 | 29,858 | 10,411 | 64,380 |
| **Total** | 59,885 | 102,084 | 2,618 | 50,645 | 24,673 | 239,905 |

## Self-Selection Bias

Self-Selection Bias arises when observed subjects voluntarily choose whether to participate in sample provision, resulting in collected data that represents only a specific group with distinct motivations or characteristics. In the context of FAERS data, the core characteristic is the database's voluntary nature: whether an adverse event is recorded depends on the reporter's willingness (e.g., healthcare professionals or patients) rather than on random sampling. For example, our analysis (see Table 2) showed that severe events are reported more frequently than non-severe events, and that female reports exceed male reports by a substantial margin. These findings suggest that reporting motivation and individual reporting behavior significantly influence observed distributions.

Collectively, these observations demonstrate that substantial bias is already embedded within FAERS before any computational analysis begins.

## 4.3 Data-to-Algorithm Biases

### Measurement Bias

Measurement Bias primarily arises from the methodology used to select, utilize, and measure specific features. This is particularly critical in the context of FAERS data, where the availability of a vast number of features challenges the researcher's familiarity with the dataset. Measurement bias was particularly evident in analyses involving ZELNORM. The database contained 3,217 female reports but only 427 male reports, representing a 7.5-fold imbalance. Such disparity can cause gender variables to function as proxies for drug accessibility rather than physiological susceptibility, producing misleading interpretations.

In the association analysis between ZELNORM and adverse events, we observed substantial differences in contingency-table structures and marked disparity in adverse signal strength between males and females for Abdominal Pain and Diarrhea. Statistical alerts were consistently stronger among females due to higher reporting volume. Figure 2 shows the findings in this case study; most detection methods (4/7) correctly identify the two signals for females but fail (1/7 or 2/7) in the male population.

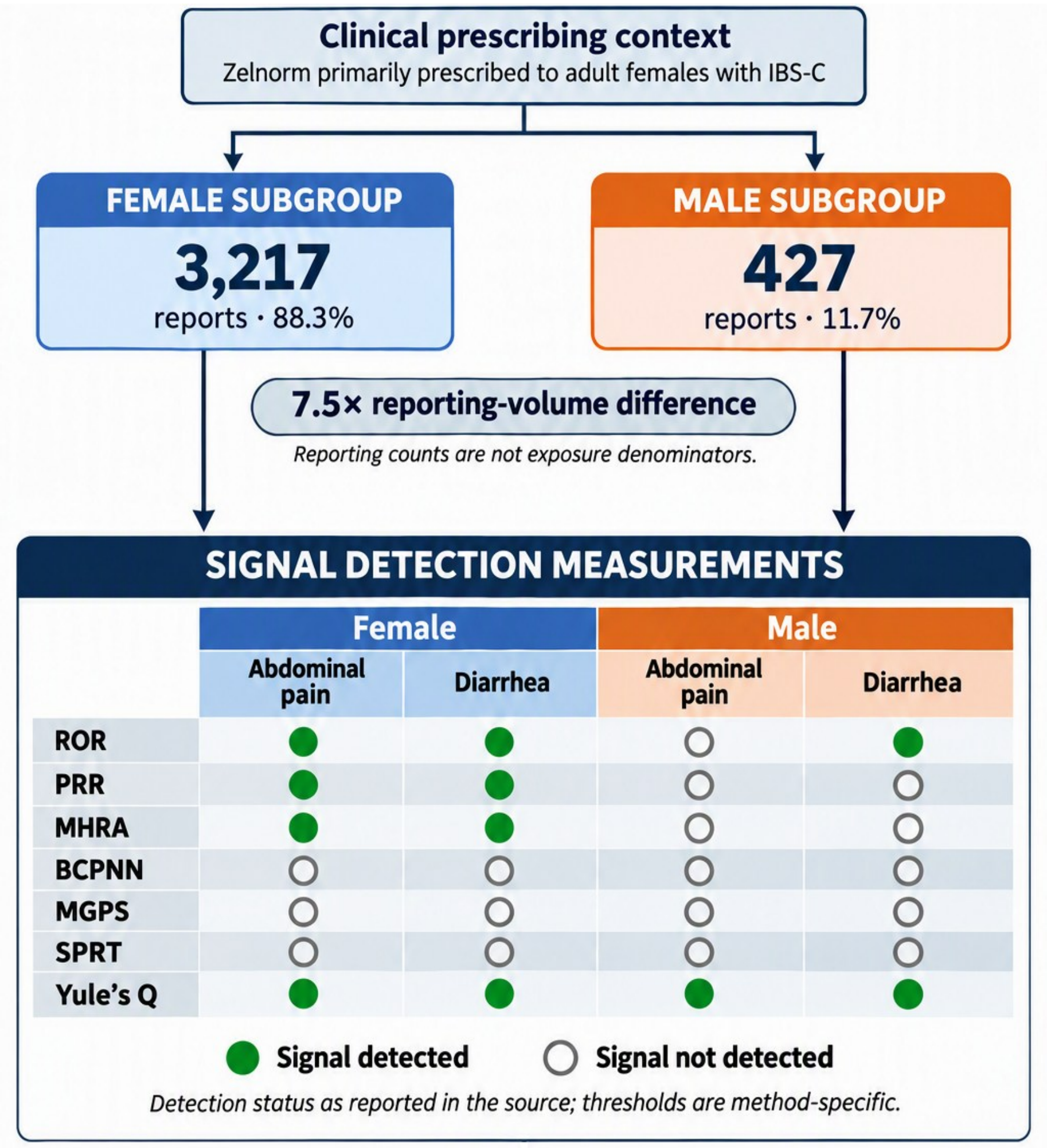

**Figure 2.** Results of marked disparity in adverse signal strength between males and females for Abdominal Pain and Diarrhea associated with ZELNORM.

## Omitted Variable Bias

Omitted Variable Bias occurs when a model lacks one or more significant variables [29][30][31]. This bias can also be identified within the FAERS data. When age-group distributions were considered in isolation (see Tables 2 and 4), adults appeared to dominate reporting activity. However, including outcome severity (see Table 5) revealed that elderly patients had substantially higher proportions of severe outcomes (80.3%). A similar observation also holds for the under-18 group; over 70% of events are severe. Omitting severity information therefore obscures clinically meaningful risk patterns.

**Table 5.** Variable omission bias demonstrated by age and outcome groups.

| Age Group | Serious Outcomes | Not serious Outcomes |
| --- | --- | --- |
| **Under 18** | **1801 (72.6%)** | 678 (27.4%) |
| **Adults** | 94198 (54.4%) | 78848 (45.6%) |
| **Elder** | **51680 (80.3%)** | 12700 (19.7%) |

## Representation Bias

Representation Bias occurs when the dataset used for model training lacks diversity. In the context of FAERS data, we observe bias in both gender and age. Drug-specific populations such as ZELNORM users disproportionately represented females (see Table 3), whereas pediatric populations were consistently underrepresented across all examined drugs (see Table 4). These imbalances create unequal opportunities for signal discovery across demographic groups.

## Aggregation Bias

Aggregation Bias arises when predictive models are estimated using aggregated population data while ignoring critical heterogeneity among subgroups, leading to erroneous assessments of specific groups. In the context of FAERS, this occurs when a specific adverse reaction poses a significant risk in a subgroup (e.g., males) but shows no significant risk in the dominant population (e.g., females). If a model is trained on aggregated data, the overwhelming noise from the dominant population can mask the subgroup signal, leading the model to incorrectly conclude that the drug does not exhibit this side effect. This bias emerged as one of the most practically important findings in this study.

Taking Hematochezia as an adverse reaction associated with the drug ZELNORM. The ZELNORM-Hematochezia case demonstrated that male-specific ADR signals were detectable when analyses were stratified by sex. As shown in Table 6, among males, four signal-detection measures (ROR, PRR, MHRA, and Yule's Q) indicated significant risk. However, after pooling male and female reports into a single analysis, only Yule's Q detected the association. This result illustrates how meaningful subgroup signals can disappear during aggregation because larger demographic groups dominate.

**Table 6.** Aggregation bias illustration for the ZELNORM-Hematochezia case.

| ADR | Gender | ROR | PRR | MHRA | BCPNN | MGPS | SPRT | Yule’Q |
|---|---|---|---|---|---|---|---|---|
| **Hematochezia** | Female | 0 | 0 | 0 | 0 | 0 | 0 | 0 |
| | Male | 1 | 1 | 1 | 0 | 0 | 0 | 1 |
| | ALL | 0 | 0 | 0 | 0 | 0 | 0 | 1 |

### Sampling Bias and Longitudinal Data Fallacy

FAERS analyses commonly use temporal sampling strategies. The Longitudinal Data Fallacy occurs when we observe data over time; analyzing long-term performance rather than a short period yields different observations. Our review indicates that signal strength can vary substantially depending on whether single-period, moving-window, or cumulative approaches are employed. Consequently, inappropriate temporal sampling strategies may introduce additional distortions into ADR surveillance systems.

Synthesizing the above observations and empirical analysis, this study clearly outlines the structural defects of FAERS data before it enters the algorithm. First, Representation Bias and Sampling Bias show that if drug pharmacological background or population composition proportions are not included during data sampling, the model may ignore minority-group features during training, thereby affecting fairness-metric performance. Second, the statistical power differences caused by Measurement Bias, combined with Aggregation Bias and Omitted Variable Bias, confirm that improper data aggregation and feature omission can mask true signals. Finally, the discovery of the Longitudinal Data Fallacy further warns of the critical impact of time scales on signal detection: whether a single, moving, or cumulative time scale is adopted, the calculated contingency table values and signal strengths may yield completely different observational results. This indicates that inconsistent selection of the time dimension can introduce significant bias in ADR monitoring results.

## 4.4 Algorithm-to-User Biases

### Algorithmic Bias

Algorithmic Bias is bias introduced by the design, optimization objectives, or usage of the algorithm itself, regardless of whether the data is biased. In the FAERS context, this bias most often appears when detecting adverse reaction signals. Different signal-detection algorithms respond differently to sparse subgroup data. ROR tends to amplify signals in small samples and may generate noisy risk estimates. In contrast, MGPS applies Bayesian shrinkage that can suppress rare but meaningful subgroup signals. Therefore, the mathematical characteristics of ADR algorithms themselves can create systematic advantages or disadvantages for minority populations. In the case study shown in Table 6, experts reach different conclusions depending on the measurements used.

### Evaluation Bias

Evaluation Bias arises during testing or validation when evaluation standards use distributions or proportions inconsistent with real-world clinical applications, leading to misleading assessments of the model's true performance. In this context, we compared the age distribution of the U.S. population from 2004 to 2019 (Figure 3.a) [32] with the age distribution of reports in FAERS during the same period (Figure 3.b). Substantial differences between FAERS age distributions and U.S. population demographics revealed. Elderly populations are overrepresented in FAERS relative to the general population, and annual reporting trends fluctuate far more than real population structures. Consequently, model evaluations conducted exclusively on FAERS data may not accurately reflect real-world performance.

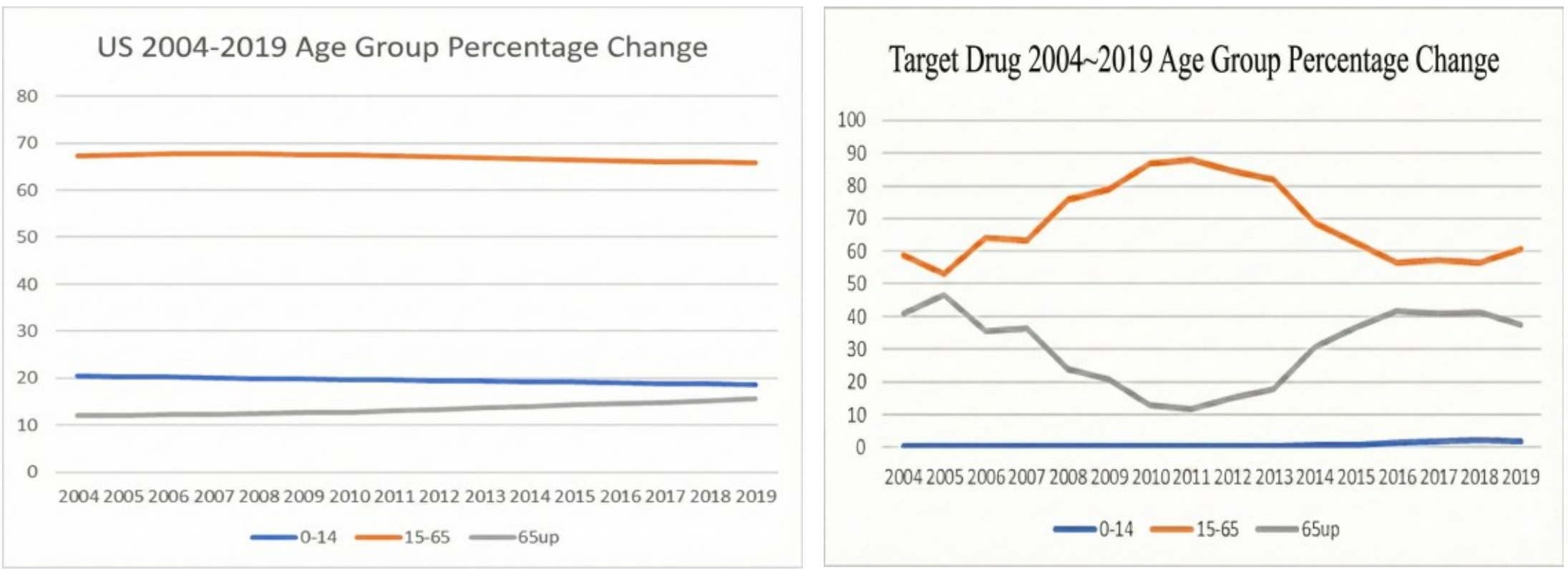

(a) (b)

**Figure 3.** Age distribution of the U.S. population from 2004 to 2019 (a) with the age distribution of reports in FAERS during the same period (b).

## 4.5 Consolidated Bias Landscape

Applying the Mehrabi framework revealed that FAERS contains 11 of 19 bias categories. The Data-to-Algorithm stage exhibited the highest concentration of bias, containing six of seven possible bias types, making it the most critical intervention point for fairness-aware pharmacovigilance. Figure 4 presents FAERS's consolidated bias landscape. These findings demonstrate that fairness challenges extend beyond data acquisition and persist throughout model development and deployment.

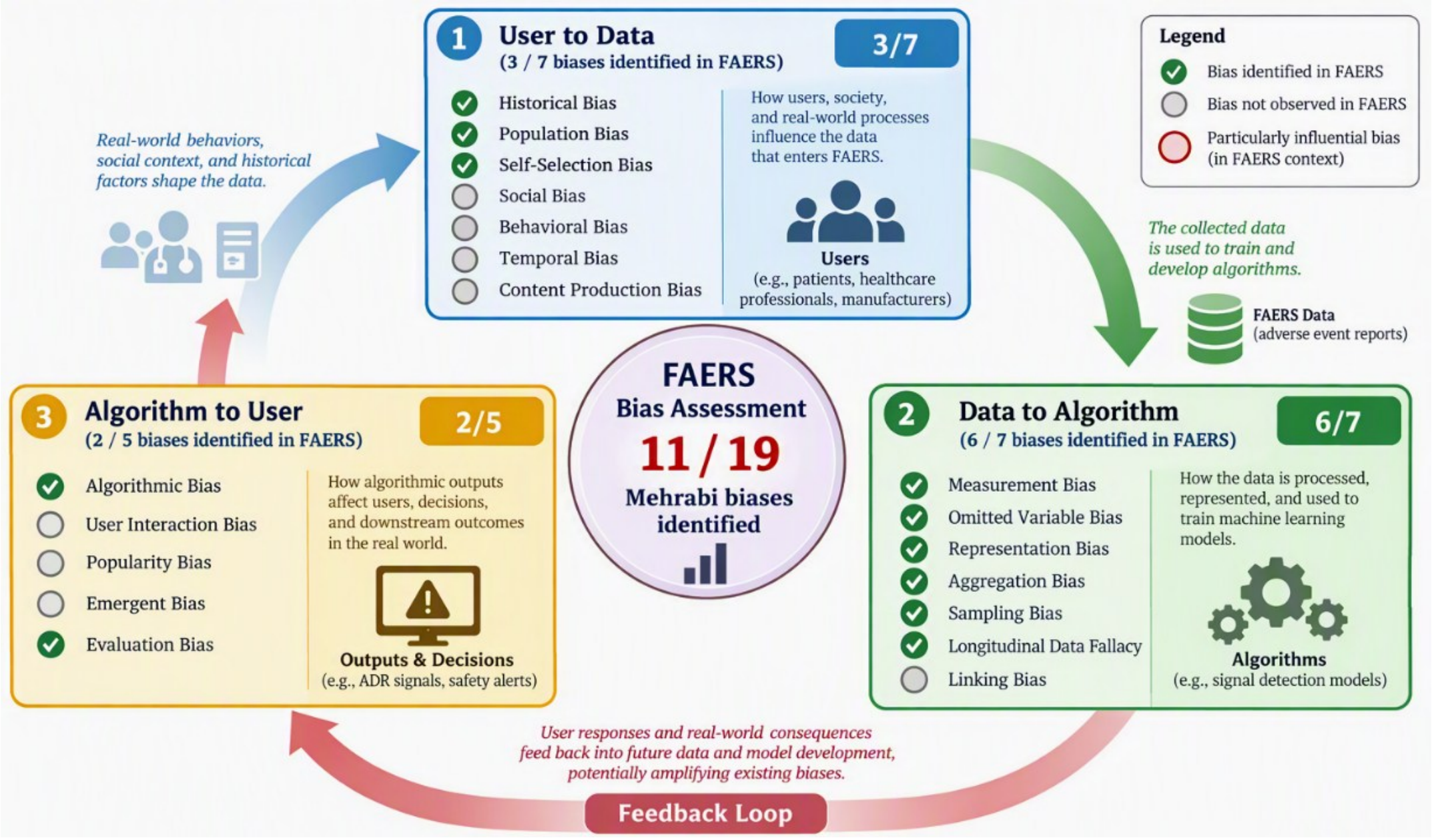

**Figure 4.** Bias Landscape of FAERS based on the Mehrabi bias framework.

# 5. Conclusion

This study presents a systematic investigation of fairness and bias within FAERS using the Mehrabi bias framework and five representative pharmacovigilance case studies. Analysis of demographic characteristics, reporting behavior, adverse-event severity, and subgroup-specific signal detection demonstrates that bias is pervasive throughout the pharmacovigilance data lifecycle. Our findings indicate that FAERS exhibits 11 identifiable bias categories, and the Data-to-Algorithm stage is the most significant source of fairness concerns. Measurement bias, representation bias, aggregation bias, omitted variable bias, and evaluation bias can substantially distort ADR signal detection and disproportionately affect minority populations. Of particular concern is the observation that subgroup-specific safety signals may disappear when demographic heterogeneity is ignored.

Future pharmacovigilance systems should incorporate demographic stratification [33], fairness-aware evaluation metrics [34], subgroup-sensitive signal detection, and bias-aware preprocessing pipelines. Future research should also investigate formal fairness metrics [35] for ADR detection models, causal approaches for bias mitigation, and robust evaluation frameworks that better reflect real-world patient populations. Such developments could improve the equity, reliability, and clinical utility of next-generation pharmacovigilance systems.